%% file: main.tex
\documentclass[10pt,logo,copyright]{nv}
\input{preamble}
\input{metadata/report-info}
\input{metadata/authors}

\input{sections/00-abstract}

\begin{document}
     \maketitle
\vspace{0pt}
\input{figures/overview}
\clearpage

\begingroup
  \setcounter{tocdepth}{2}
  \setlength{\parskip}{0pt}
  \setlength{\baselineskip}{16pt}
  \hypersetup{linktoc=all}
  \pdfbookmark[1]{Contents}{contents}
  \tableofcontents
\endgroup
\clearpage

\begingroup
  \setlength{\baselineskip}{13.2pt}
  \input{sections/01-introduction}
  \clearpage
\endgroup

\input{sections/03-method}
\input{sections/04-experimental-setup}
\input{sections/05-results}
\begingroup
  \setlength{\baselineskip}{14pt}
  \setlength{\parskip}{8pt plus 1pt minus 1pt}
  \input{sections/02-related-work}
  \Needspace{10\baselineskip}
  \input{sections/07-conclusion}
  \par
\endgroup

\ifhasreferences
  \clearpage
  {\small\raggedright
    \setlength{\baselineskip}{10.6pt}
    \interlinepenalty=10000
    \setlength{\bibsep}{1.5pt plus 0.5pt minus 0.5pt}
    \renewcommand{\bibsection}{%
      \section*{\refname}%
      \phantomsection
      \addcontentsline{toc}{section}{\refname}}
    \bibliographystyle{unsrtnat}
    \bibliography{references/references}
  }
\fi

\clearpage
\appendix
\input{sections/appendix}

\end{document}

%% file: preamble.tex
\usepackage[square,sort,comma,numbers]{natbib}
\usepackage[section]{placeins}
\usepackage{float}
\usepackage{longtable}

\newcommand{\methodname}{Robota-RSI}
\newif\ifhasreferences
\hasreferencestrue

\makeatletter
\newcommand{\runningtitle}[1]{\gdef\@runningtitle{#1}}
\renewcommand{\abscontent}{%
  \noindent\parbox{\linewidth}{\absfont
    \textbf{Abstract:}\nobreakspace\theabstract}%
  \@ifundefined{@keywords}{}{%
    \vskip1em\noindent\keywordsfont Keywords: \@keywords}%
}
\makeatother

\renewcommand{\titlefont}{\color{nvidiagreen}\normalfont\bfseries\fontsize{16}{19}\selectfont}
\newcommand{\reporttable}{\small
  \renewcommand{\arraystretch}{1.16}
  \setlength{\tabcolsep}{5pt}
  \arrayrulecolor{black!35}}
\newcommand{\tablehead}[1]{\textbf{#1}}
\newcommand{\tablegroup}[1]{{\color{nvidiagreen!65!black}\bfseries #1}}

\graphicspath{{figures/}{assets/}}
\hypersetup{colorlinks=true,linkcolor=nvidiagreen,citecolor=nvidiagreen,
  urlcolor=nvidiagreen,
  pdfsubject={Technical report}}

%% file: metadata/report-info.tex
\title{Robota-RSI: Toward Unified Harness Pre-Training,\\
Consolidation, and Post-Training for Robot-Use Agents}
\runningtitle{Robota-RSI: Unified Harness Pre-Training, Consolidation, and Post-Training}
\hypersetup{pdftitle={Robota-RSI: Toward Unified Harness Pre-Training, Consolidation, and Post-Training for Robot-Use Agents}}
\renewcommand{\today}{December 8, 2026}
\newcommand{\reportprojecturl}{https://robota-ai.github.io/robota-rsi/}

%% file: metadata/authors.tex
\newcommand{\reportauthormark}[1]{\raisebox{0.55ex}{\normalfont\scriptsize #1}}
\newcommand{\reportauthorline}[1]{{\normalfont\bfseries\upshape
  \fontsize{10pt}{14pt}\selectfont #1}}
\author{%
  \makebox[\linewidth][l]{%
  \begin{minipage}{\textwidth}
  \raggedright
  \reportauthorline{\mbox{Yunze Liu\reportauthormark{*}},
    \mbox{Jing Wang\reportauthormark{*}},
    \mbox{Jin Cao\reportauthormark{*}},
    \mbox{Haonan Ge\reportauthormark{*}},
    \mbox{Wenkun He}, \mbox{Zhuoyang Zhang}, \mbox{Dantong Niu},
    \mbox{Yunong Liu}, \mbox{Boyi Li}, \mbox{Zhen Dong}, \mbox{Yuke Zhu},
    \mbox{Linxi \textquotedblleft{}Jim\textquotedblright{} Fan}, \mbox{Song Han},
    \mbox{Han Cai\reportauthormark{\ensuremath{\dagger}}}}
  \par\vspace{5pt}
  {\normalfont\fontsize{10pt}{12pt}\selectfont NVIDIA\par}
  \vspace{4pt}
  {\normalfont\color{black!75}\fontsize{8pt}{10pt}\selectfont
    \reportauthormark{*}\,Equal contribution.\quad
    \reportauthormark{\ensuremath{\dagger}}\,Corresponding author.\par}
  \vspace{4pt}
  {\normalfont\fontsize{9pt}{11pt}\selectfont
    \href{\reportprojecturl}{\reportprojecturl}\par}
  \end{minipage}%
  }%
}
\hypersetup{pdfauthor={Yunze Liu, Jing Wang, Jin Cao, Haonan Ge, Wenkun He,
Zhuoyang Zhang, Dantong Niu, Yunong Liu, Boyi Li, Zhen Dong, Yuke Zhu, Linxi (Jim) Fan, Song Han, Han Cai}}

%% file: sections/00-abstract.tex
\begin{abstract}
\methodname{} automates recursive self-improvement of robot-use harnesses.
Coding agents revise harness instructions and executable tools using
execution feedback while model weights remain fixed. Pre-training learns
one shared strategy and executable library across
source tasks. Consolidation packages tool compositions, checks, and recovery
into skills exposed as native tools, producing \emph{Robota-Harness}. Post-training adapts
the strategy of a separate copy to each target task, retaining the inherited
skills. On 34 RoboDojo
configurations, Robota-Harness raises Opus 5.5 success from 9.1\% to 49.4\%.
On jointly successful layouts, it runs $1.49\times$ faster and reduces model
cost by 45.5\% relative to the pretrained harness.
The Opus-pretrained and consolidated harnesses transfer unchanged to PEAR
and GPT-6.2 Astra. Direct reuse of Robota-Harness yields 24.4\% and
65.3\% success, respectively.
With a platform adapter, the same strategy and tools also transfer to
LIBERO-Long, raising Opus 5.5 success from 56\% to 80\% on unseen initial
states. On ten RoboWild tasks, post-training from Robota-Harness reaches mean final task
progress of 0.488 versus 0.293 from scratch after 30 updates per task.
Post-training in a real-to-sim reconstruction of a dual-arm YAM cell
transfers to the real robot for Mahjong Kong and Logo Assembly.
\end{abstract}

%% file: figures/overview.tex
\begingroup
\setlength{\intextsep}{4pt}
\captionsetup[figure]{skip=6pt}
\begin{figure}[H]
\centering
\includegraphics[width=\linewidth]{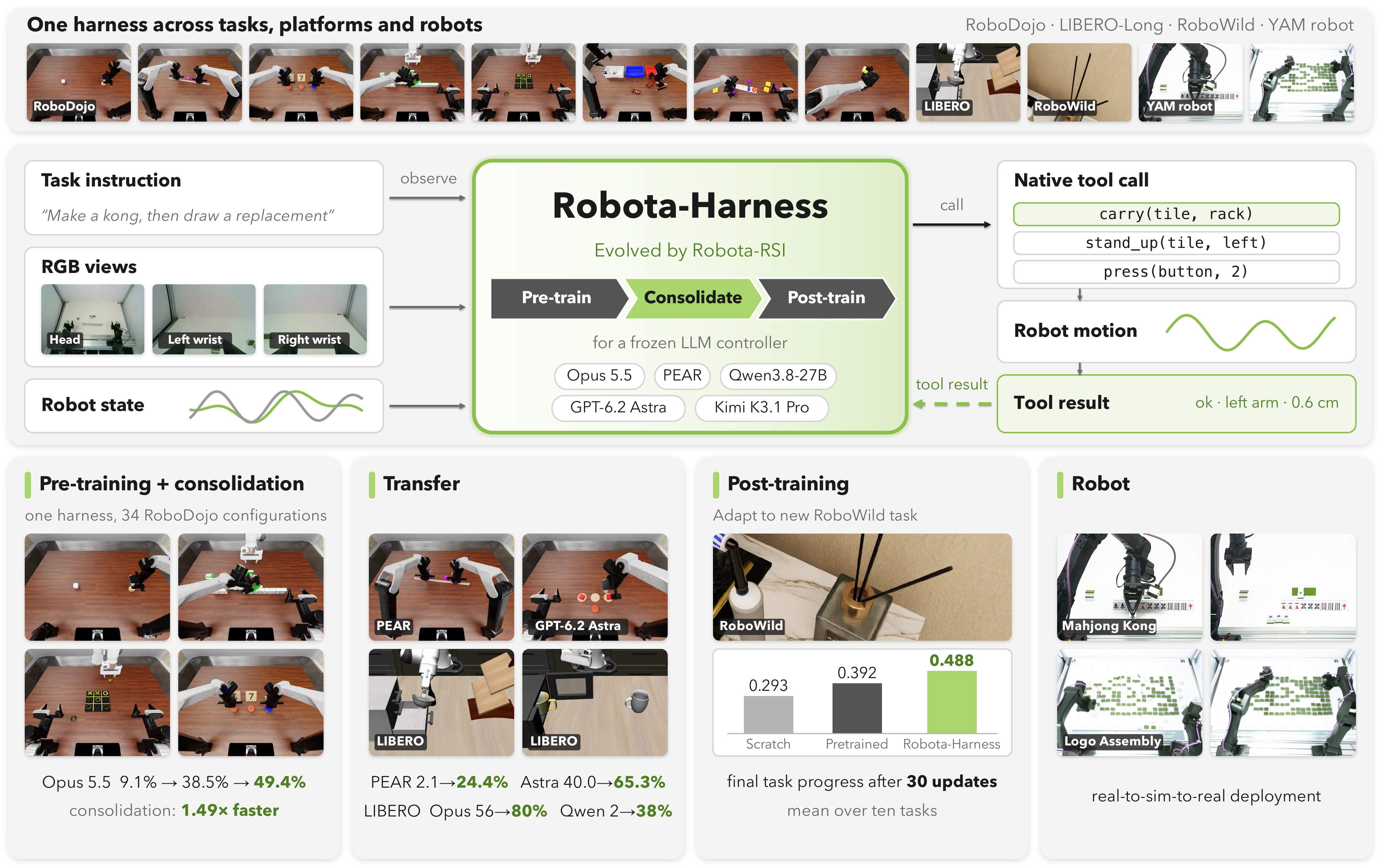}
\caption{Robota-RSI evolves one shared Robota-Harness through pre-training
and consolidation. Its skills, exposed as native tools, combine perception, motion,
verification, and recovery, allowing a frozen controller to act through
compact tool calls. The shared strategy and library transfer across
backbones and platforms, while post-training adapts independent copies to
target tasks. The lower panels summarize RoboDojo performance, transfer,
RoboWild adaptation, and robot demonstrations.}
\label{fig:overview}
\end{figure}
\endgroup

%% file: sections/01-introduction.tex
\section{Introduction}
\label{sec:introduction}

Robot-use agents translate visual observations and task instructions into
physical actions. Reliable manipulation requires localizing objects, checking
reachability, maintaining grasps, verifying placement, and recovering from
contact errors. These procedures recur across tasks, but their execution
depends on the current scene and intermediate outcomes. The challenge is
to accumulate this knowledge in a form that transfers across tasks and
model backbones.

Programs and skill libraries make perception, control, and feedback
procedures reusable~\citep{liang2022code,wang2023voyager,lu2026aspire}.
Recent robot-use agents improve policy code, prompts, and shared libraries
from execution feedback~\citep{lai2026agentic,wang2026rpg,hu2026coap}.
This knowledge must support efficient execution across source tasks and
provide a reusable starting point for adaptation to new tasks.

We introduce \methodname{}, a framework that automates recursive
self-improvement (RSI) of a robot \emph{harness}: instructions that guide
the controller and executable tools and skills that implement robot behavior.
Coding agents revise these assets using execution feedback while model
weights stay fixed. The framework has three stages:
\textbf{Harness Pre-training}, \textbf{Harness Consolidation}, and
\textbf{Harness Post-training} (Figure~\ref{fig:overview}). Pre-training
learns one harness across source tasks. Consolidation packages its capabilities
into the shared \textbf{Robota-Harness}.
Post-training adapts independent copies to target tasks.

During pre-training, every source task uses the same strategy and executable
library. A coding agent compares execution traces with stronger
task-specific reference runs, identifies reusable lessons, and proposes
changes to instructions and code. Targeted tests and evaluation across
the source suite guide retention.

With the pretrained harness, the controller writes a program at each
decision to coordinate perception, motion, verification, and recovery.
Consolidation packages recurring subgoals into skills exposed as native tools.
A call such as \texttt{carry(object, target)}
executes the subgoal's actions, checks, and bounded recovery in code, then
returns a compact tool result. Robota-Harness remains shared across the
source suite and provides the starting point for post-training. Target-task
feedback revises each copy's strategy while the inherited library stays fixed.
Each target strategy builds on execution procedures tested across source tasks,
learning how to select and coordinate them for its own goal.

On 34 RoboDojo configurations, pre-training raises
Opus 5.5 success from 9.1\% without harness to 38.5\%, and consolidation
raises it to 49.4\%. On the 101 layouts solved by both learned harnesses,
consolidation reduces mean completion time from 10.12 to 6.81 minutes and
model cost by 45.5\%.

Without backbone-specific RSI, the pretrained harness raises PEAR success
from 2.1\% to 16.8\% and GPT-6.2 Astra success from 40.0\% to 48.5\%.
Direct reuse of the Opus-consolidated Robota-Harness raises success further
to 24.4\% on PEAR and 65.3\% on GPT-6.2 Astra.
On LIBERO-Long, Robota-Harness with a new platform adapter raises Opus 5.5
success from 56\% to 80\% on unseen initial states.

On ten RoboWild tasks, post-training from Robota-Harness reaches mean final
task progress of 0.488 after 30 RSI updates per task, compared with 0.293
from scratch and 0.392 from the pretrained harness. Task-specific
post-training in a real-to-sim reconstruction of the cell also transfers to
a real dual-arm robot for Mahjong Kong and Logo Assembly.

\noindent Our contributions are:
\begin{itemize}[leftmargin=*,topsep=2pt,itemsep=2pt,parsep=0pt]
  \item \textbf{A framework for harness self-improvement.} We automate
  execution-guided revisions to a shared strategy and executable library,
  produce Robota-Harness through pre-training and consolidation, and
  adapt task-specific copies through post-training with fixed model weights.
  \item \textbf{Consolidation into efficient native tools.} We package
  pretrained tools, checks, and local recovery into callable skills,
  raising success while reducing execution cost.
  \item \textbf{Transfer across backbones, benchmarks, and tasks.} We
  demonstrate harness reuse across backbones and benchmarks, stronger
  task adaptation at a fixed update budget, and real-to-sim-to-real
  deployment on a dual-arm robot.
\end{itemize}

%% file: sections/03-method.tex
\section{Learning and Reusing a Unified Harness}
\label{sec:method}

The \methodname{} framework uses a coding-agent loop to revise harness
instructions and code from execution feedback while keeping model weights
fixed. Shared pre-training and consolidation produce \emph{Robota-Harness},
and post-training adapts an independent copy to each target task
(Figure~\ref{fig:lifecycle}).

\input{figures/lifecycle}

\subsection{One Persistent Harness Across Tasks}
\label{sec:harness}

We represent a harness as $H=(P,\mathcal{L})$, where $P$ is its strategy and
$\mathcal{L}$ its executable library. Skills combine the perception and
control operations provided by tools into procedures with checks and recovery.

All source tasks use the same $H$. The controller uses task instructions,
object measurements, and episode state to choose a program, tool sequence,
and routine parameters. Episode memory resets between executions, while
learned instructions and code persist.

\subsection{Pre-Training: Accumulating Shared Capabilities}
\label{sec:pretraining}

Pre-training starts from the without-harness baseline $H_0$ with Opus 5.5
and revises one strategy and executable library across 27 RoboDojo tasks.
The Opus 5.5 reviser uses maximum reasoning effort to compare shared-harness
strategies, traces, and scores with stronger references from earlier
task-specific RSI runs on matched layouts. Score gaps help it identify
lessons to incorporate into the shared strategy.

\begin{figure}[!htbp]
\centering
\includegraphics[width=\linewidth]{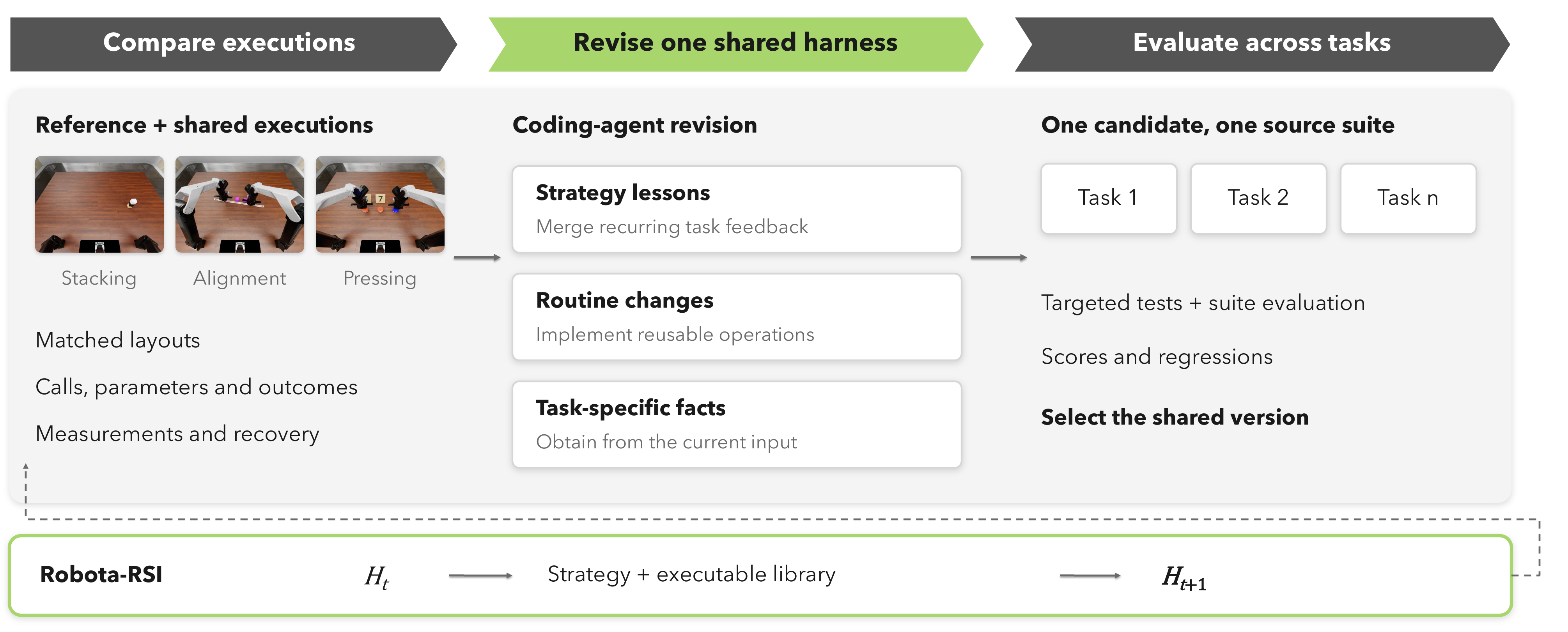}
\caption{Pre-training improves one strategy and library across source tasks.
The coding agent uses matched-layout comparisons to identify reusable
lessons and revise the shared harness. Targeted tests and source-suite
evaluations guide selection for the next iteration.}
\label{fig:rsi}
\end{figure}

Reviser proposals and direct edits update the strategy, routines, and
calling guidance. Strategy checks preserve tool
references and reject task-specific names. Targeted tests check the modified
behaviors, while development scores and regressions across the source suite
guide selection of $H_{\mathrm{pre}}$ (Figure~\ref{fig:rsi}).

\Needspace{6\baselineskip}
\subsection{Consolidation: Producing an Efficient Robota-Harness}
\label{sec:consolidation}

\begin{figure}[!htbp]
\centering
\includegraphics[width=\linewidth]{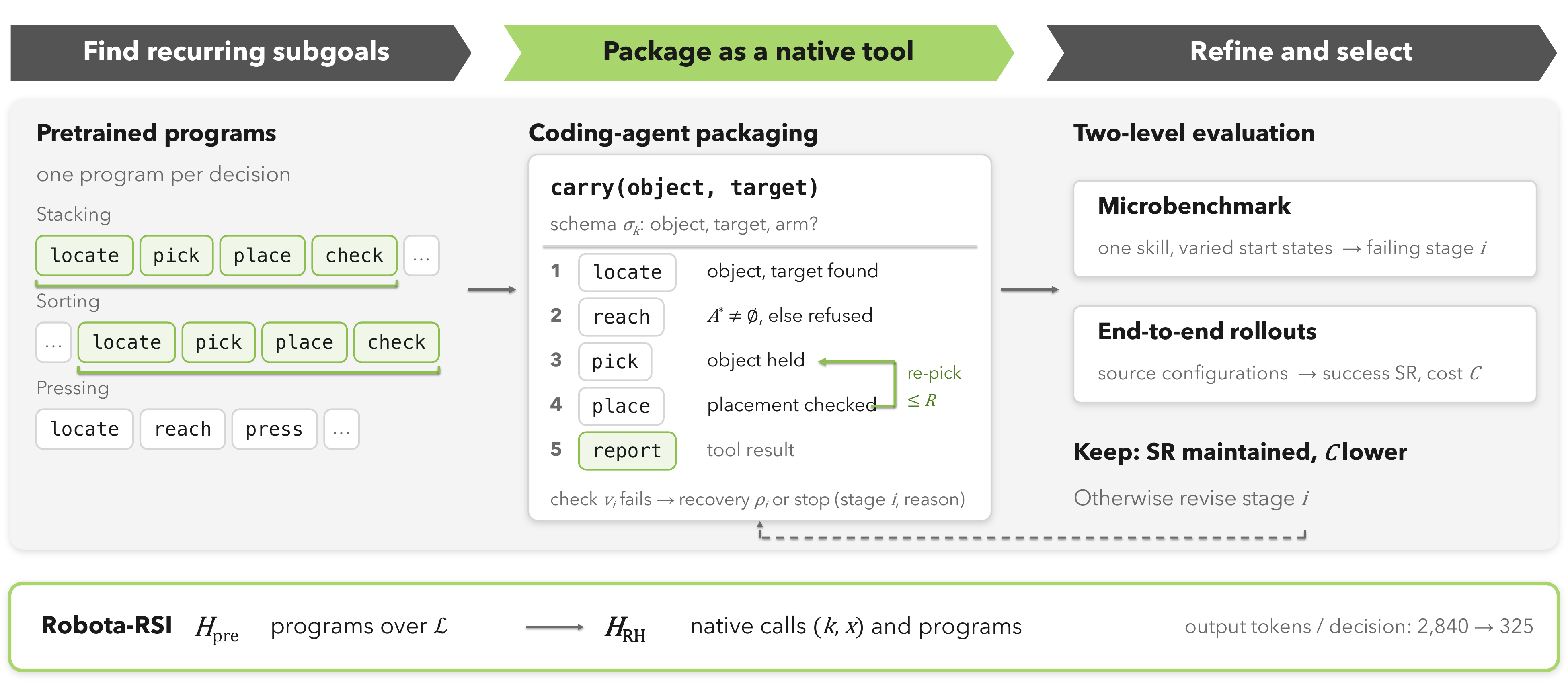}
\caption{Consolidation turns repeated tool sequences into checked native
skills. Left: task programs share a recurring sequence. Centre:
the coding agent adds checks and bounded recovery, as in \texttt{carry}.
Right: microbenchmarks diagnose skill failures, and
end-to-end rollouts guide refinement using success and execution cost.}
\label{fig:consolidation}
\end{figure}

The coding agent packages recurring tool compositions as skills and
refines them under the objective
\begin{equation}
 H_{\mathrm{RH}}\in\arg\min_{H\in\mathcal{N}(H_{\mathrm{pre}})} C(H)
 \quad\text{subject to}\quad
 \mathrm{SR}(H)\ge \mathrm{SR}(H_{\mathrm{pre}}),
 \label{eq:consolidation}
\end{equation}
Here $\mathrm{SR}$ is the mean success rate over source configurations,
$C$ is the expected execution cost per episode, and
$\mathcal{N}(H_{\mathrm{pre}})$ contains harnesses reachable from
$H_{\mathrm{pre}}$ through these revisions. The selected
\emph{Robota-Harness}, $H_{\mathrm{RH}}$, initializes downstream
post-training (Figure~\ref{fig:consolidation}).

\paragraph{Execution cost.}
For an episode with controller decisions $t=1,\dots,N$,
\begin{equation}
 C(H)=\mathbb{E}\Big[\sum_{t=1}^{N}\big(
 \lambda_{\mathrm{in}}n^{\mathrm{in}}_t+\lambda_{\mathrm{cache}}n^{\mathrm{cache}}_t
 +\lambda_{\mathrm{out}}n^{\mathrm{out}}_t\big)\Big],
 \label{eq:cost}
\end{equation}
where $n^{\mathrm{in}}_t$, $n^{\mathrm{cache}}_t$, and $n^{\mathrm{out}}_t$ count
uncached input, cached input, and output tokens, and $\lambda$ denotes their prices,
with $\lambda_{\mathrm{cache}}\le\lambda_{\mathrm{in}}<\lambda_{\mathrm{out}}$.
Consolidation shortens the controller's outputs, which can lower $C$ even
when the number of decisions $N$ and cached input increase
(Section~\ref{sec:accel-results}).

\paragraph{From traces to skills.}
With the pretrained harness, the controller writes programs that chain
primitive tools and check their outcomes. Recurring subgoals share a
structure across tasks: a scene precondition, a sequence of primitives,
and a verified postcondition, such as an object resting inside its target.
The coding agent packages each such sequence as a skill
\begin{equation}
 k(x)=\big\langle (g_1,v_1,\rho_1),\dots,(g_n,v_n,\rho_n)\big\rangle ,
 \label{eq:skill}
\end{equation}
which runs primitive $g_i$, tests its result with check $v_i$, and applies
recovery $\rho_i$ at most $R_i$ times if the check fails. If recovery fails,
execution stops and returns the failed stage $i$ and its reason. Arguments
$x$ specify the object, destination, arm, and other quantities that vary
between calls. The skill measures the remaining scene-dependent quantities
at runtime. Checks and recovery execute locally.

\paragraph{Invocation interface.}
Robota-Harness exposes each skill through the model API as a native tool
with a name, a short description, and a JSON argument schema. The controller
uses native calls by default and can invoke \texttt{run\_program} to execute
a program (Section~\ref{sec:architecture}).

\paragraph{Refinement and selection.}
Simulator microbenchmarks test each skill from varied start states and
identify the stage $i$ where it fails. End-to-end rollouts on source
configurations measure $\mathrm{SR}$ and the cost terms in
Equation~\eqref{eq:cost}. The coding agent then revises the failing stage's
primitive, check, or recovery. Revisions are retained when these evaluations
show lower execution cost with maintained or improved rollout success.

\input{figures/tool-composition}

\Needspace{6\baselineskip}
\paragraph{Tool capability families.}
The library contains five tool families. \emph{Perception and geometry}
localize objects and estimate supports, while \emph{planning} checks
reachability and constructs motions. \emph{Manipulation} grasps, transports,
and places objects, \emph{verification} checks grip retention and placement,
and \emph{local recovery} applies~bounded~corrections.

\paragraph{Composition patterns.}
\looseness=-1
The shared skills use four composition patterns
(Figure~\ref{fig:tool-composition}).
\emph{Sequential composition} orders localization,
grasping, placement, and verification in \texttt{carry} (a).
\emph{Feasibility-guided selection} checks each arm's reach at the object
and destination before motion (b). \emph{Feedback-driven correction}
uses placement checks to trigger bounded re-picking and placement (c).
\emph{Resumable coordination} preserves execution state across controller
decisions: \texttt{stand\_up} pauses for a wrist-view orientation decision
and resumes the two-arm handoff (d).

\Needspace{5\baselineskip}
\subsection{Robota-Harness Architecture}
\label{sec:architecture}

\begin{figure}[H]
\centering
\includegraphics[width=\linewidth]{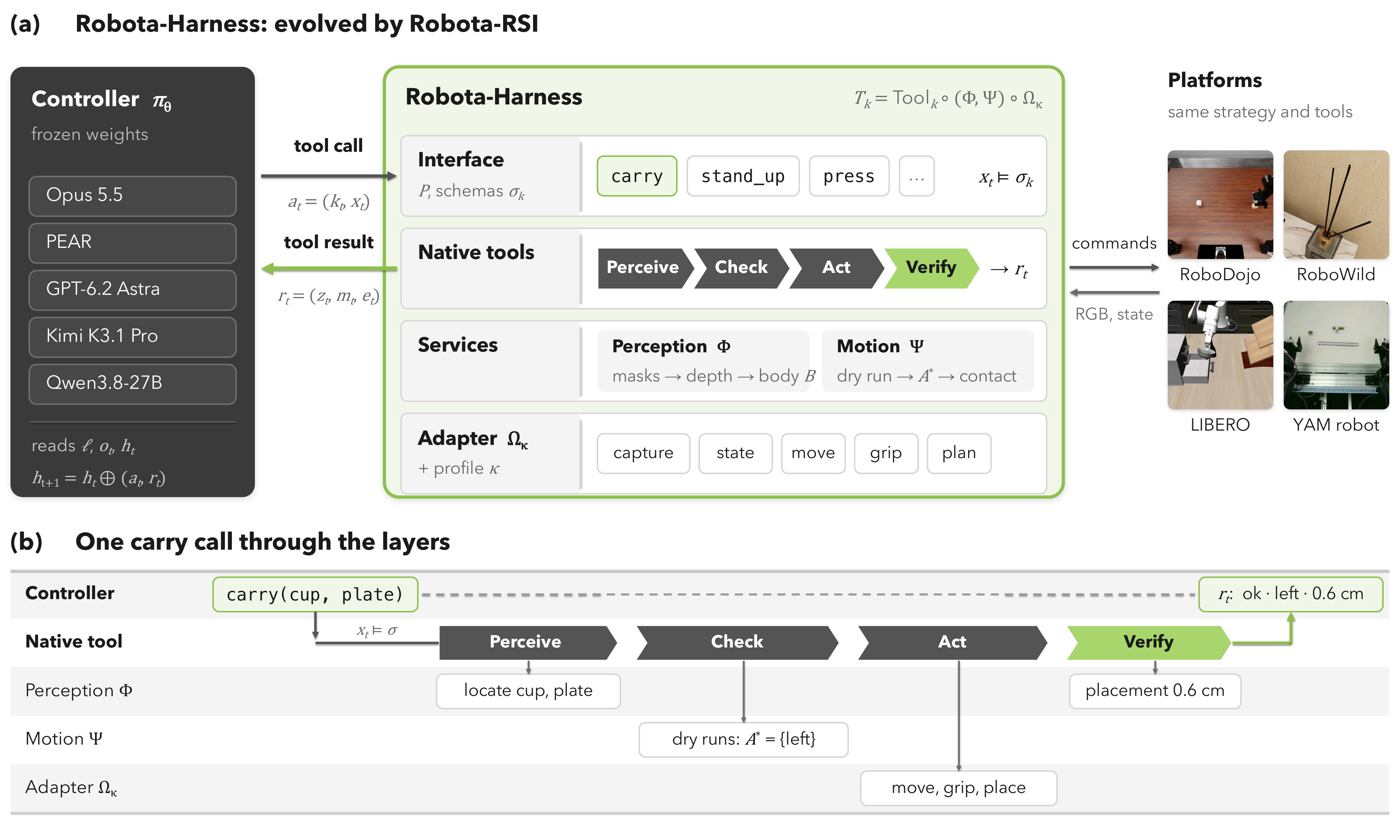}
\caption{Robota-Harness connects a controller with fixed weights to shared
tools and platform adapters. (a) Native tools use common perception and
motion services connected to each platform through an adapter and profile.
(b) An example \texttt{carry} call passes through the layers and returns a
compact tool result.}
\label{fig:architecture}
\end{figure}

\Needspace{9\baselineskip}
\paragraph{Decisions and tool results.}
Let $\mathcal{K}$ be the native tools, each with a JSON argument schema
$\sigma_k$. At step $t$ the controller emits one call
\begin{equation}
 a_t=(k_t,x_t)\sim\pi_\theta(\cdot\mid P,\ell,o_t,h_t),
 \qquad k_t\in\mathcal{K},\quad x_t\models\sigma_{k_t},
 \label{eq:call}
\end{equation}
where $P$ is the strategy, $\ell$ the task instruction, $o_t$ the current
images and robot readings, and $h_t$ the interaction history. The harness
executes the tool on platform state $s_t$ with profile $\kappa$ and returns:
\begin{equation}
 (r_t,s_{t+1})=T_{k_t}(x_t;\,s_t,\kappa),\qquad
 r_t=(z_t,m_t,e_t),\qquad
 h_{t+1}=h_t\oplus(a_t,r_t),
 \label{eq:receipt}
\end{equation}
The result contains status
$z_t\in\{\textsf{ok},\textsf{refused},\textsf{failed}\}$, key measurements
$m_t$, and the failed stage and reason $e_t$ when execution stops. The
history stores calls and tool results. Intermediate motions and measurements
remain inside the tool.

\paragraph{Layers.}
Each tool uses two shared services, perception $\Phi$ and motion $\Psi$.
These services access the platform through adapter operations
$\Omega_\kappa=\{\textsf{capture},\textsf{state},\textsf{move},\textsf{grip},\textsf{plan}\}$:
\begin{equation}
 T_k=\mathrm{Tool}_k\circ(\Phi,\Psi)\circ\Omega_\kappa .
 \label{eq:layers}
\end{equation}
Profile $\kappa$ records table height, arm bases, gripper width, camera
calibration, and the depth source. A new adapter and profile connect the
same strategy and tools to a new platform.

\paragraph{Perception from RGB.}
For camera $c$, the pose $(R_c,\mathbf{t}_c)$ is captured with its image.
Given intrinsics $K_c$, a pixel $\mathbf{u}$ with estimated depth
$d_c(\mathbf{u})$ maps to
\begin{equation}
 X_c(\mathbf{u})=R_c\,d_c(\mathbf{u})\,K_c^{-1}\tilde{\mathbf{u}}+\mathbf{t}_c .
 \label{eq:lift}
\end{equation}
Text-prompted segmentation~\citep{carion2025sam3} gives a mask $M_c$ in each
camera. Depth combines a learned prior from Depth Anything
3~\citep{lin2025da3} with RoMa correspondences~\citep{edstedt2024roma}
triangulated using known camera poses. The fused object point cloud is
\begin{equation}
 B=\textstyle\bigcup_c\{X_c(\mathbf{u}) : \mathbf{u}\in M_c\setminus M^{\mathrm{robot}}_c\},
 \label{eq:body}
\end{equation}
from which a query returns the centre, extent, and top height.

\paragraph{Planning before motion.}
The tool selects an arm only when dry runs succeed at both subgoal endpoints:
\begin{equation}
 A^\ast=\{\,j : \mathrm{IK}_j(g_{\mathrm{obj}})\wedge\mathrm{IK}_j(g_{\mathrm{dst}})
 \wedge \mathrm{Plan}_j\ \text{is collision-free}\,\},
 \label{eq:feasible}
\end{equation}
using inverse kinematics and collision-checked planning~\citep{sundaralingam2023curobo}.
If $A^\ast=\emptyset$, the call returns \textsf{refused} before any motion.
Execution prefers straight Cartesian segments near objects and stops at
contact when the tracking error
$\lVert p_{\mathrm{cmd}}-p_{\mathrm{meas}}\rVert$ exceeds a threshold
$\epsilon$.

\Needspace{11\baselineskip}
\subsection{Post-Training: Adapting Robota-Harness to a Target Task}
\label{sec:posttraining}

For each target task $i$, \methodname{} adapts an independent copy of
Robota-Harness. RoboWild post-training updates the strategy and keeps the
inherited library fixed. After $b$ RSI updates, the task harness is
\begin{equation}
 H_i^{(b)}=(P_i^{(b)},\mathcal{L}_{\mathrm{RH}}),
 \qquad P_i^{(0)}=P_{\mathrm{RH}}.
 \label{eq:adapt}
\end{equation}
The reviser uses target-task traces and outcomes to change how the strategy
selects, sequences, and checks inherited operations. Each task adapts its
own strategy while the shared source harness remains fixed.

%% file: figures/lifecycle.tex
\begin{figure}[H]
\centering
\includegraphics[width=\linewidth]{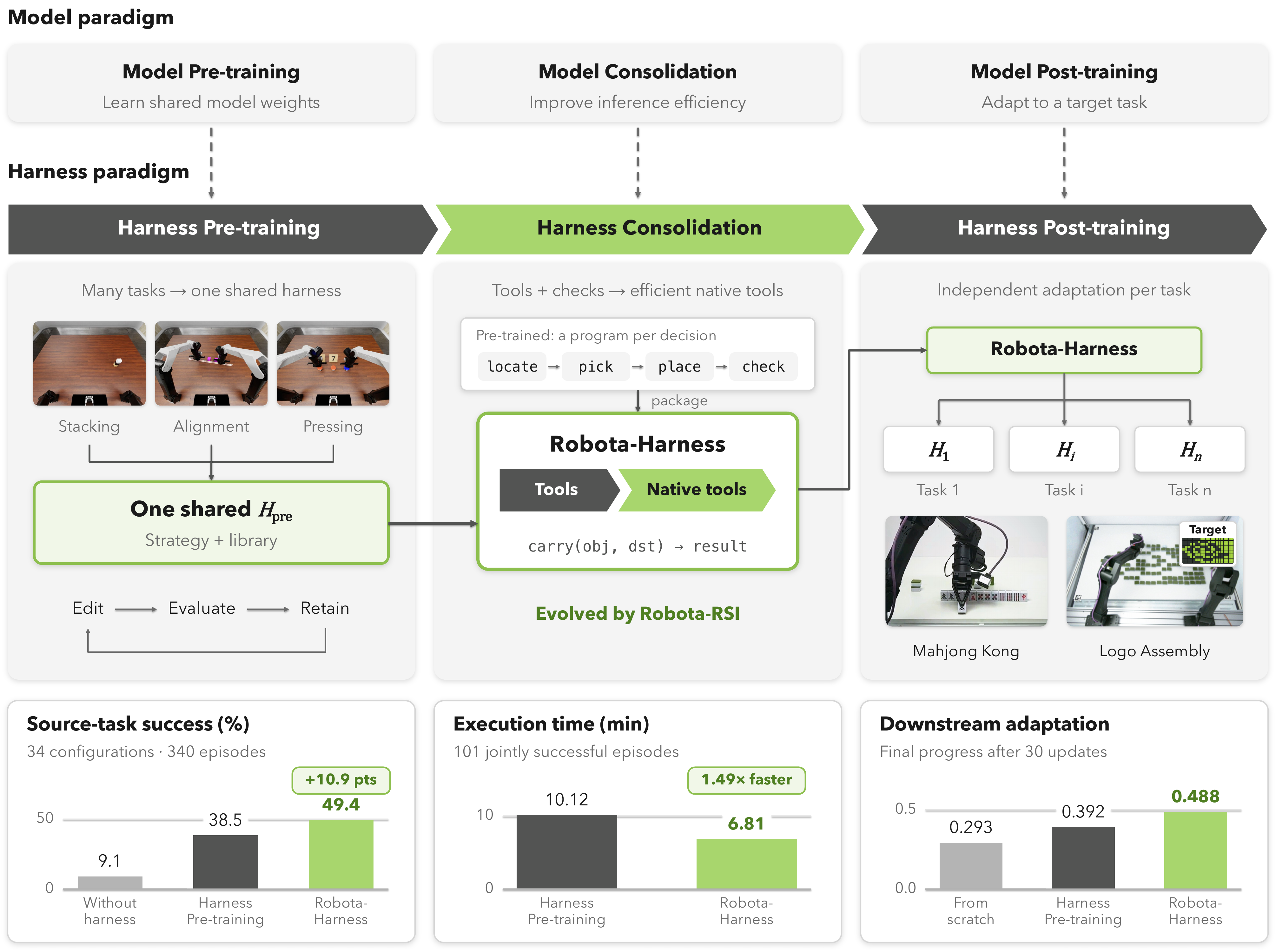}
\caption{Pre-training and consolidation produce one shared Robota-Harness,
and post-training adapts a separate copy to each target task. The upper row
compares these stages with model training, and dashed arrows mark the
analogy. Lower panels show Opus 5.5 source-task success, execution time on
101 layouts solved by both learned harnesses, and final RoboWild progress
after 30 updates.}
\label{fig:lifecycle}
\end{figure}

%% file: figures/tool-composition.tex
\begin{figure}[!htbp]
\centering
\includegraphics[width=\linewidth]{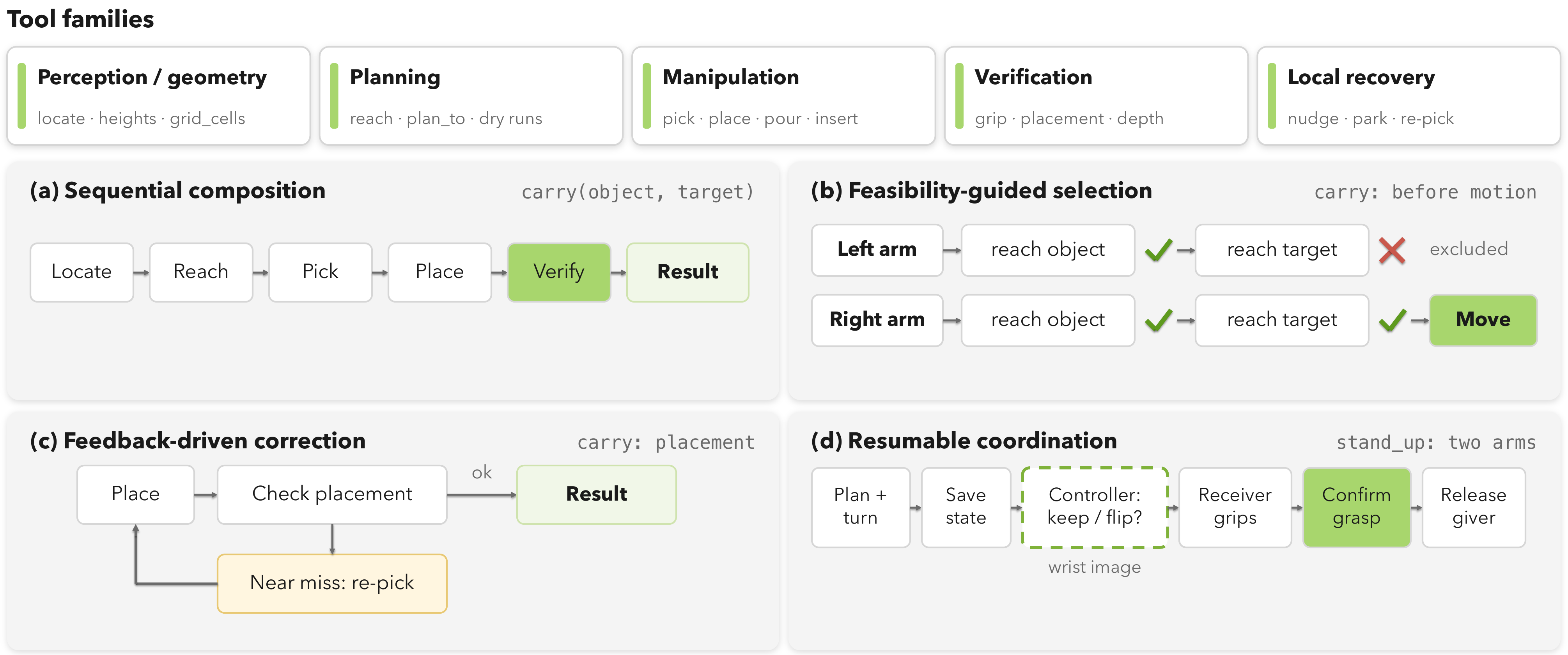}
\caption{Shared skills combine five tool families into four execution patterns.
(a) \texttt{carry} sequences localization, planning, grasping, placement,
and verification. (b) Reachability checks select an arm before motion.
(c) Placement feedback triggers a bounded retry. (d) \texttt{stand\_up}
pauses for the controller's orientation decision, then resumes a two-arm
handoff. A skill can combine several patterns.}
\label{fig:tool-composition}
\end{figure}

%% file: sections/04-experimental-setup.tex
\section{Experimental Setup}
\label{sec:setup}

\paragraph{Controllers and shared assets.}
We evaluate the proprietary models Claude Opus 5.5 and GPT-6.2 Astra and
the open-weight Qwen3.8-27B-PEAR (PEAR)~\citep{tang2026pear}, keeping
model weights fixed. For each harness setting, all RoboDojo tasks share
one strategy and executable library.

\paragraph{Observations and baselines.}
The harness receives task text, RGB images, estimated depth, and robot
state. The \emph{without harness} baselines use PEAR's original prompt,
per-arm end-effector action interface, three RGB views, proprioception, and
observation history. The Opus 5.5 baseline initializes pre-training as $H_0$
and shares the final system's USD 4 model budget.

\paragraph{RoboDojo task selection.}
We retain 27 of 42 RoboDojo tasks~\citep{chen2026robodojo} after reviewing mass, dimensions, friction,
collision geometry, and joints.
We use the original physics, assets, and scoring (Appendix~\ref{app:task-selection}).

\paragraph{RoboDojo evaluation.}
\looseness=-1
The 27 base tasks and seven randomized variants form
34 configurations in six categories: Open (6), Generalization (7),
Generalization (random) (7), Precision (5), Long-Horizon (5), and Memory (4).
We evaluate ten episodes per configuration, totaling 340 per system, and match
layouts across harness settings within each backbone. Both Opus 5.5 and
the PEAR reference use layouts seen during development.

\paragraph{RoboWild post-training.}
For each of ten Mobile ALOHA tasks, we compare three initializations:
the without-harness baseline (from scratch), the pretrained harness, and
Robota-Harness. The controller and reviser use Opus 5.5 with high reasoning
effort. Each run revises the strategy while keeping its inherited tools fixed,
with a 600-step native control limit.

For each task and initialization, we evaluate the initial strategy and each
of 30 updates four times, totaling 124 development episodes. We select the
strategy with the highest development progress for four independent test
executions, totaling 40 final test episodes per initialization across ten tasks.
All repeats use the same authored scene.
Appendix~\ref{app:transfer-protocol} defines scoring and selection.

\paragraph{PEAR comparison.}
We compare PEAR without harness, the transferred pretrained harness, and
transferred Robota-Harness. Both learned harnesses preserve the Opus 5.5
strategy and routines without PEAR-specific RSI.

\paragraph{GPT-6.2 Astra comparison.}
Three settings use GPT-6.2 Astra with high reasoning effort: without harness,
the transferred pretrained harness, and transferred Robota-Harness. Both
learned harnesses transfer directly from Opus 5.5 without target-backbone RSI.

\paragraph{Kimi K3.1 Pro comparison.}
We evaluate Kimi K3.1 Pro without harness and with the Opus-consolidated
Robota-Harness on the same 340 episodes, without Kimi-specific RSI.

\paragraph{LIBERO transfer.}
We test cross-benchmark transfer on the ten LIBERO-Long
tasks~\citep{liu2023libero}. Robota-Harness retains its strategy and native
tools and adds a LIBERO adapter and profile for the single-arm Panda.
Shared tool settings were adjusted on LIBERO development initial states.
Testing uses five unseen initial states per task, giving 50 paired episodes
per setting. Both settings use Opus 5.5 with high reasoning effort,
a USD 4 model budget, and the official step limits.
The without-harness baseline uses PEAR's LIBERO prompt and end-effector action
interface. The open-weight base Qwen3.8-27B, run at its highest reasoning setting,
runs 48 paired episodes per setting (Table~\ref{tab:libero-transfer}).

\paragraph{Serving and execution.}
Opus 5.5 settings differ in serving route and termination procedure.
PEAR settings differ in context window and serving concurrency.
PEAR+Robota-Harness permits 100 controller decisions and 90 minutes per
episode. GPT-6.2 Astra+Robota-Harness permits 100 model calls, 90 minutes,
and USD 50 per episode. Its pretrained setting permits four hours, and its
without-harness baseline uses a 256K-token context budget.

\paragraph{Performance and resource use.}
Success rate is the fraction of episodes satisfying native success criteria.
Native task scores are normalized to $[0,1]$ and averaged equally across configurations.
Resource comparisons on jointly successful episodes use only layouts solved by both
systems. Opus 5.5 runtime covers end-to-end episode execution.
PEAR resource measurements cover 32 configurations.

%% file: sections/05-results.tex
\section{Experiments}
\label{sec:experiments}

We first evaluate shared pre-training and consolidation on RoboDojo, then
task-specific post-training on RoboWild and a robot, and finally transfer
across backbones and to LIBERO.

\subsection{Shared Harness Pre-Training on RoboDojo}
\label{sec:dojo-results}

Robota-RSI pre-training raises Opus 5.5 success from 31/340 (9.1\%) without
a harness to 131/340 (38.5\%). The learned strategy and executable library
are shared across all 34 configurations. Table~\ref{tab:robodojo-baselines}
places the final, consolidated Robota-Harness alongside the local baselines
and official agents~\citep{robodojoLeaderboard2026}.

\input{tables/robodojo-baselines}

\Needspace{6\baselineskip}
\subsection{Harness Consolidation}
\label{sec:accel-results}

\begin{figure}[!htbp]
\centering
\includegraphics[width=\linewidth]{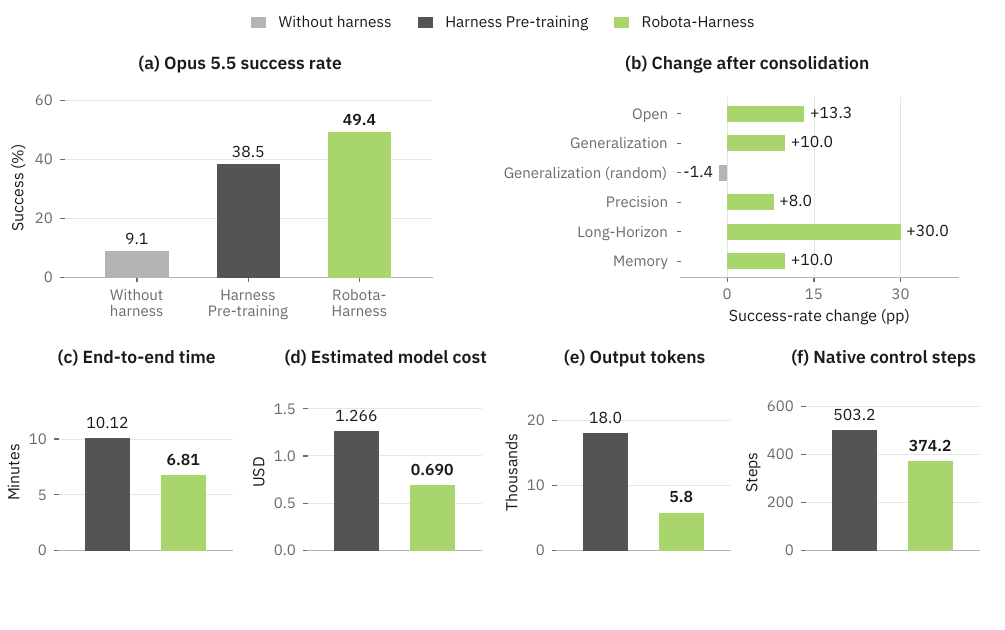}
\caption{Effect of consolidation on Opus 5.5. Overall success (a) and
changes by task category (b) use 340 development episodes per setting.
Time, estimated model cost, output tokens, and native control steps (c--f) are means
over the 101 layouts solved by both learned harnesses.}
\label{fig:opus-acceleration}
\end{figure}

\paragraph{Opus 5.5 performance.}
Consolidating the pretrained harness raises success from 38.5\% to 49.4\%
and task score from 0.485 to 0.549 across 340 matched development episodes
(Table~\ref{tab:opus-consolidation}). It solves 67 previously failed episodes,
while 30 previous successes become failures. Five of the six categories
improve, led by Long-Horizon, which rises from 24.0\% to 54.0\% success.
Generalization (random) falls from 37.1\% to 35.7\%
(Figure~\ref{fig:opus-acceleration}).

\input{tables/opus-consolidation}

\paragraph{Opus 5.5 execution cost.}
On the 101 layouts both harnesses solve, consolidation reduces mean
completion time from 10.12 to 6.81 minutes ($1.49\times$ faster) and
estimated model cost from USD 1.266 to USD 0.690, a reduction of
45.5\% (Table~\ref{tab:opus-consolidation}). Native control steps fall
by 25.6\%.

The controller now invokes native tools instead of generating programs,
cutting output per decision from about 2,840 to 325 tokens. Although
decisions increase from 6.35 to 17.99 per matched episode, output tokens
fall from 18,046 to 5,846. Higher input-token usage raises total tokens
from 597K to 783K.

On the 28 layouts solved by both Robota-Harness and the without-harness
baseline, completion time falls from 12.65 to 5.19 minutes and estimated
model cost from USD 1.372 to USD 0.519.

\begin{figure}[!htbp]
\centering
\includegraphics[width=\linewidth]{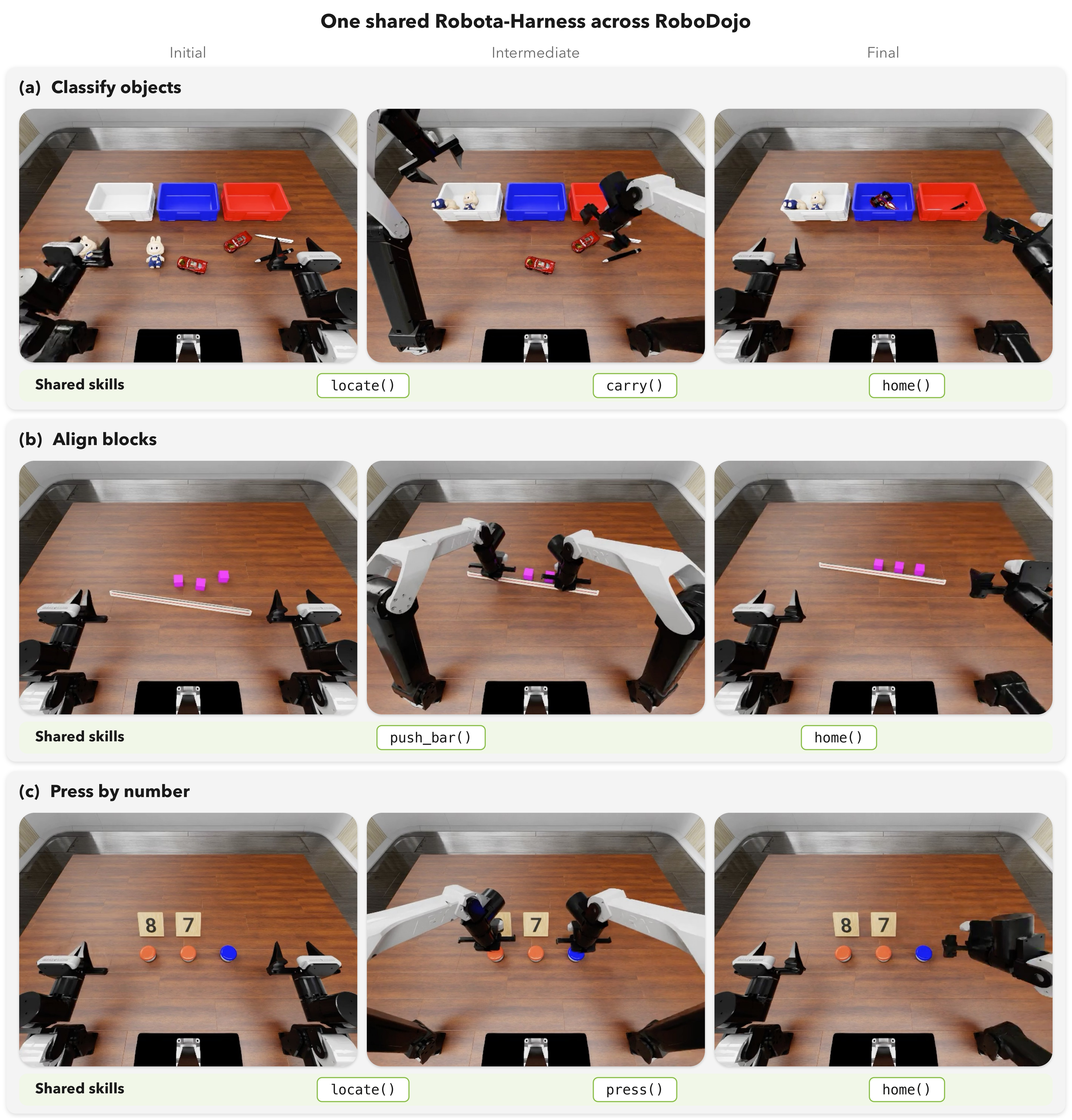}
\caption{\looseness=-1 Shared skills across RoboDojo tasks. Recorded executions show the
same PEAR Robota-Harness sorting objects (a), aligning blocks (b), and
pressing buttons (c).}
\label{fig:dojo-capabilities}
\end{figure}

\paragraph{Changes to shared skills.}
Make Kong rises from 0/10 to 10/10 successful layouts after single-arm table
staging and regrasping are replaced by a checked two-arm handoff.
Play Tic Tac Toe rises from 3/10 to 10/10. Together, the two tasks account
for 17 of the 37 additional successes. Build Tower falls from 2/10 to 0/10.
The shared library supports sorting, alignment, and button pressing
(Figure~\ref{fig:dojo-capabilities}).

\Needspace{9\baselineskip}
\subsection{Post-Training from Robota-Harness on RoboWild}
\label{sec:transfer-results}

On ten RoboWild tasks, we post-train a separate strategy from three
initializations: from scratch, the pretrained harness, and Robota-Harness.
Each run keeps its inherited tool library fixed.

\paragraph{Final evaluation after 30 updates.}
Post-training from Robota-Harness reaches mean final task progress of 0.488,
compared with 0.392 from the pretrained harness and 0.293 from scratch.
Native success is 6/40 (15.0\%), 2/40 (5.0\%), and 1/40 (2.5\%), respectively
(Table~\ref{tab:robowild-acceptance}).

\input{tables/robowild-acceptance}

\begin{figure}[!htb]
\centering
\includegraphics[width=\linewidth]{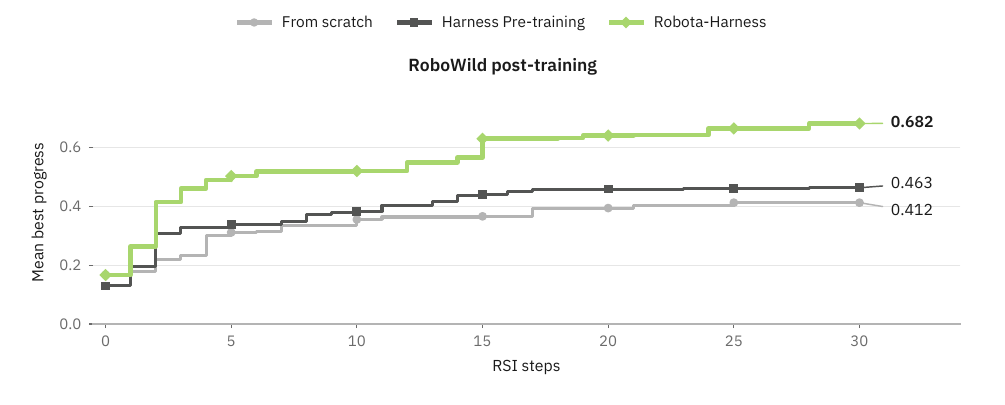}
\caption{RoboWild post-training over 30 RSI steps from three initializations. Each curve
averages the best development progress seen so far on each of ten tasks.
Each checkpoint evaluates four episodes per task.}
\label{fig:transfer-curves}
\end{figure}

\Needspace{6\baselineskip}
\paragraph{Development trajectories.}
Although Robota-Harness and from-scratch learning start at similar progress
(0.166 and 0.167), they reach mean best development progress of 0.682 and
0.412, respectively. Starting from the pretrained harness reaches 0.463
(Figure~\ref{fig:transfer-curves}).

\Needspace{7\baselineskip}
\paragraph{Task-level outcomes.}
After 30 updates, starting from Robota-Harness yields higher best
development progress than starting from scratch on seven tasks, ties on
two, and lower progress on one. Relative to the pretrained initialization,
it improves six tasks, ties three, and falls below on one
(Figure~\ref{fig:deployment}).

\begingroup
\setlength{\intextsep}{3pt}
\captionsetup[figure]{skip=7pt}
\begin{figure}[H]
\centering
\includegraphics[width=0.90\linewidth]{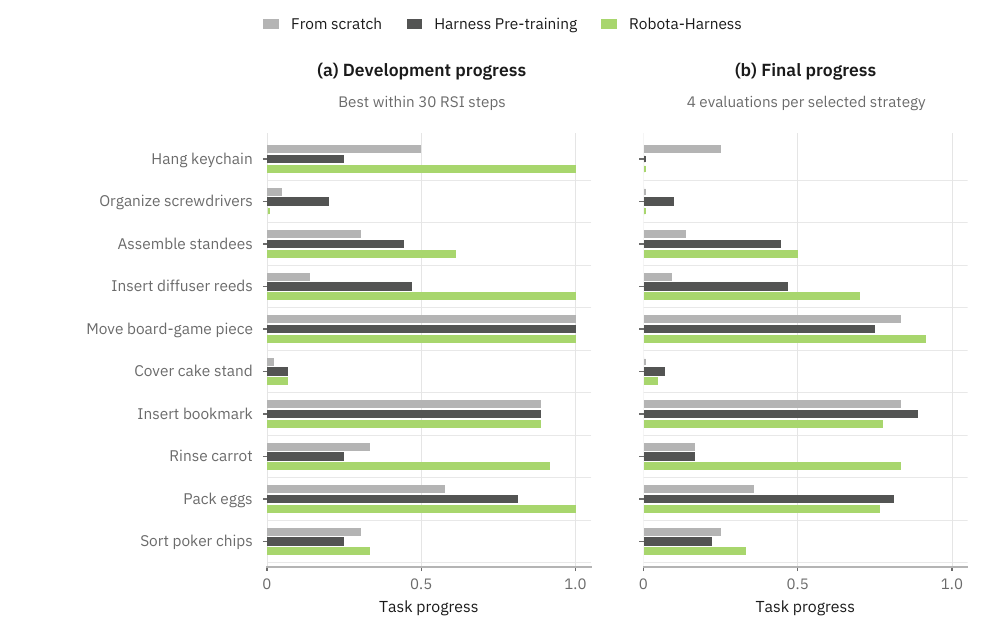}
\caption{\looseness=-1 Task-level RoboWild results from three initializations. Panel (a)
shows the best progress during development. Panel (b) shows final progress
over four independent executions of each selected strategy in the same
task scene.}
\label{fig:deployment}
\end{figure}
\endgroup

\begin{figure}[!htbp]
\centering
\includegraphics[width=0.95\linewidth]{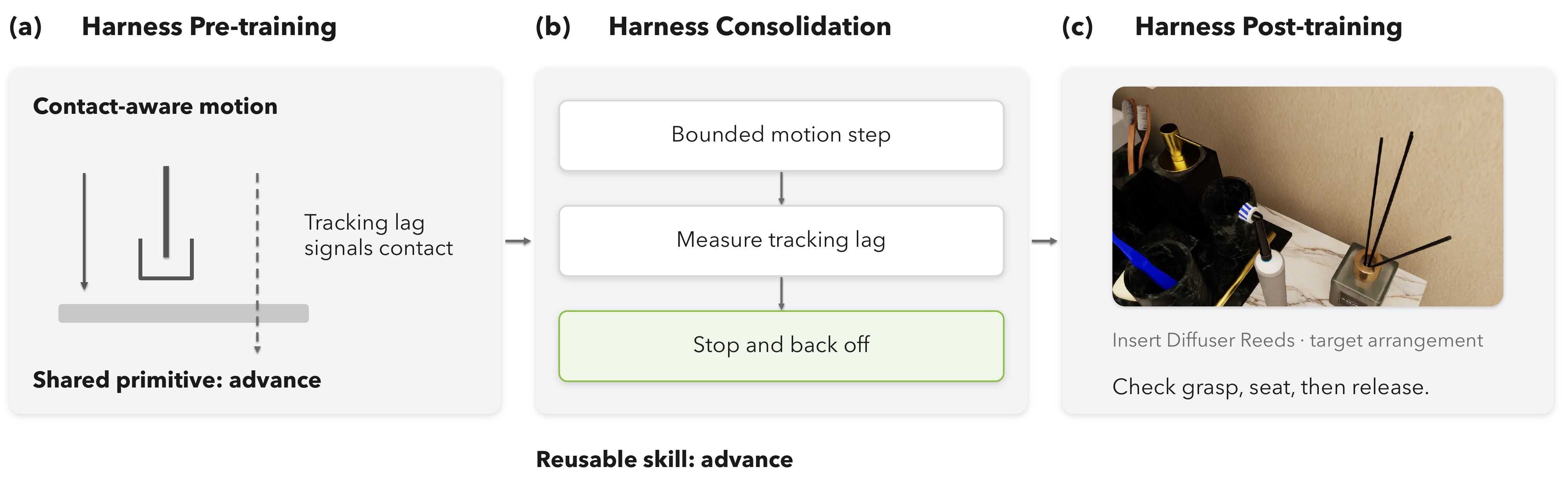}
\caption{Pre-training supplies \texttt{advance} (a), which consolidation
packages with bounded motion, contact checks, and backoff (b). Post-training
adapts the task strategy around this fixed skill. Panel (c) shows the target
arrangement for Insert Diffuser Reeds.}
\label{fig:transfer-case}
\end{figure}

\Needspace{7\baselineskip}
\paragraph{Reusing contact-aware insertion.}
The pretrained \texttt{advance} routine detects contact from the gap between
commanded and measured motion. Consolidation packages bounded motion, contact
checks, and backoff into a skill used by compound insertion routines.
On RoboWild's Insert Diffuser Reeds, this skill seats reeds in a bottle.
Post-training adjusts grasp checks, positioning between reeds, and release
at the first bottom contact while keeping the tool fixed
(Figure~\ref{fig:transfer-case}). The selected strategy
succeeds in two of four final tests, compared with none from either
alternative initialization.

\FloatBarrier
\subsection{Task-Specific Deployment}
\label{sec:real-demo}

\begin{figure}[!htbp]
\centering
\includegraphics[width=\linewidth]{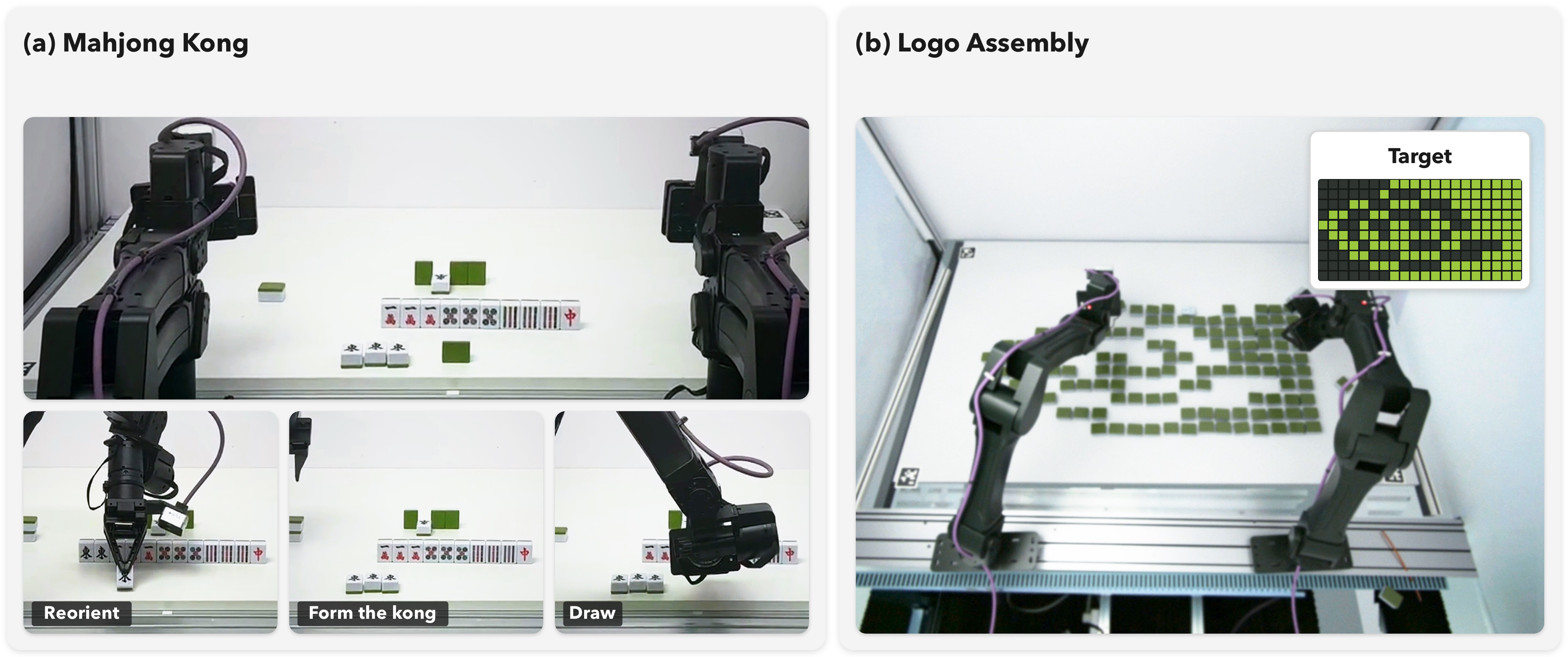}
\caption{Dual-arm YAM demonstrations after task-specific post-training in
simulation. In Mahjong Kong (a), the robot forms a kong and draws a
replacement tile. In Logo Assembly (b), it assembles the pattern shown
in the inset.}
\label{fig:deployment-demos}
\end{figure}

We rebuild the YAM cell in simulation through real-to-sim and use
Robota-RSI to post-train an independent copy there with Opus 5.5 at
maximum reasoning effort. The adapted copies then transfer directly to the
real robot, and real failures return to the simulation before the next real
run. In Mahjong Kong, the robot
reorients tiles, forms a kong, and draws a replacement tile. In Logo
Assembly, repeated tile placement forms a target pattern
(Figure~\ref{fig:deployment-demos}).

\FloatBarrier
\Needspace{9\baselineskip}
\subsection{Transfer Across Backbones and Benchmarks}
\label{sec:cross-backbone-transfer}
\label{sec:pear-transfer}
\label{sec:astra-transfer}

We finally test whether the shared harness can be reused with a different
controller or platform. Both the pretrained and consolidated Opus 5.5
harnesses transfer unchanged to PEAR and GPT-6.2 Astra. The consolidated
Robota-Harness also transfers directly to Kimi K3.1 Pro.
These deployments require no backbone-specific RSI.
Each controller uses one shared harness across all 34 RoboDojo configurations.

\paragraph{Shared capabilities generalize across backbones.}
Direct transfer raises PEAR success from 2.1\% to 16.8\% and GPT-6.2 Astra
success from 40.0\% to 48.5\% (Table~\ref{tab:cross-backbone}).

\begin{figure}[!t]
\centering
\includegraphics[width=0.92\linewidth]{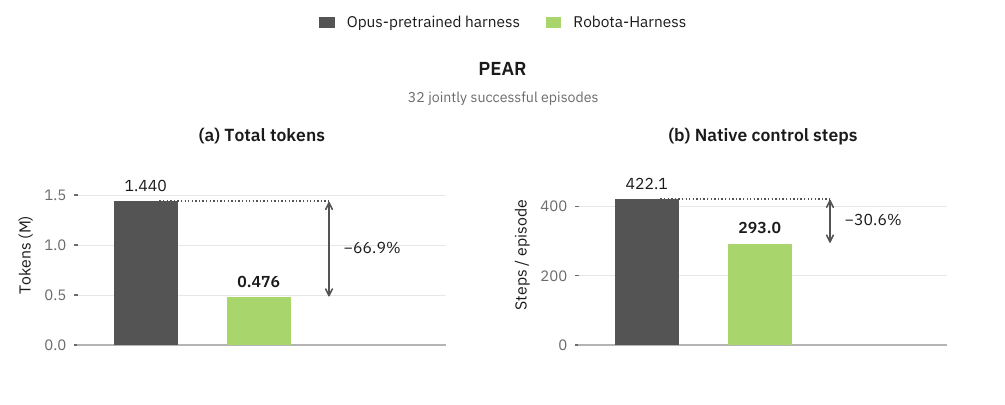}
\caption{\looseness=-1 PEAR execution resources for directly transferred Opus 5.5
harnesses on 32 jointly successful RoboDojo layouts. Bars show per-episode
means before and after consolidation, with arrows marking reductions
in total tokens and native control steps.}
\label{fig:cross-backbone-resources}
\end{figure}

\input{tables/cross-backbone}

\Needspace{8\baselineskip}
\paragraph{Consolidation improves transferred performance.}
Direct transfer of the Opus-consolidated Robota-Harness raises PEAR success
from 16.8\% to 24.4\% and GPT-6.2 Astra success from 48.5\% to 65.3\%.
Direct deployment with Kimi K3.1 Pro raises success from 19/340 (5.6\%)
without harness to 86/340 (25.3\%).
With the same harness, GPT-6.2 Astra solves 81 of Kimi's 86 successful episodes.

\paragraph{PEAR resource use.}
On the 32 PEAR layouts solved by both learned harnesses, consolidation
reduces total token use by 66.9\% and native control steps by 30.6\%
(Figure~\ref{fig:cross-backbone-resources}).

\paragraph{Cross-benchmark transfer to LIBERO.}
\looseness=-1
With a new adapter, profile, and tool settings, the same strategy and native
tools drive a single-arm Panda in LIBERO (Table~\ref{tab:libero-transfer}).
For Opus 5.5 on LIBERO-Long, success on unseen initial states rises from
56\% to 80\%, median model calls fall from 33 to 5, and model cost from
USD 1.19 to 0.29 per episode. The base Qwen3.8-27B, without PEAR's robot
training, rises from 1/48 to 18/48.

\input{tables/libero-transfer}

\FloatBarrier

%% file: tables/robodojo-baselines.tex
\begin{table}[!htbp]
\centering
\caption{RoboDojo success and task score across the same 34 configurations
for official agents, local baselines, and shared Robota-Harness.}
\label{tab:robodojo-baselines}
\reporttable
\begin{tabularx}{\linewidth}{@{}Xlrr@{}}
\toprule
\tablehead{Method} & \tablehead{Evaluation} & \shortstack{\tablehead{Success}\\\tablehead{(\%)}} & \tablehead{Task score}\\
\midrule
\multicolumn{4}{@{}l}{\tablegroup{Official Agent Track}}\\
WorldScape-R$^2$SI (Agent + WAM) & Leaderboard & 39.2 & 0.476\\
GPT-6 Astra (direct control) & Leaderboard & 25.6 & 0.320\\
GPT-5.5 & Leaderboard & 0.4 & 0.005\\
\midrule
\multicolumn{4}{@{}l}{\tablegroup{Local baseline}}\\
Opus 5.5 (without harness) & Local reproduction & 9.1 & 0.117\\
PEAR (without harness) & Local reproduction & 2.1 & 0.030\\
GPT-6.2 Astra (without harness) & Local reproduction & 40.0 & 0.474\\
\midrule
\multicolumn{4}{@{}l}{\tablegroup{Shared Robota-Harness}}\\
\rowcolor{nvidiagreen!5}
Opus 5.5+Robota-Harness & Development & \textbf{49.4} & \textbf{0.549}\\
\rowcolor{nvidiagreen!5}
PEAR+Robota-Harness & Direct transfer & \textbf{24.4} & \textbf{0.286}\\
\rowcolor{nvidiagreen!5}
GPT-6.2 Astra+Robota-Harness & Direct transfer & \textbf{65.3} & \textbf{0.717}\\
\bottomrule
\end{tabularx}
\end{table}

%% file: tables/opus-consolidation.tex
\begin{table}[!htbp]
\centering
\caption{Opus 5.5 before and after consolidation: performance across the
development panel and execution resources on layouts solved by both harnesses.}
\label{tab:opus-consolidation}
\reporttable
\begin{tabularx}{\linewidth}{@{}Xrr@{}}
\toprule
\tablehead{Metric} & \tablehead{Harness Pre-training} & \tablehead{Robota-Harness}\\
\midrule
\multicolumn{3}{@{}l}{\tablegroup{Development panel: 34 configurations, 340 episodes per system}}\\
Successful episodes & 131 & 168\\
Success rate (\%) & 38.5 & \textbf{49.4}\\
Task score & 0.485 & \textbf{0.549}\\
\midrule
\multicolumn{3}{@{}l}{\tablegroup{Common successful episodes: 101 matched pairs}}\\
Input tokens & 579,113 & 777,017\\
Output tokens & 18,046 & 5,846\\
Total tokens & 597,158 & 782,863\\
\addlinespace[3pt]
Controller decisions & 6.35 & 17.99\\
Native control steps & 503.25 & 374.19\\
\addlinespace[3pt]
\rowcolor{nvidiagreen!5}
Estimated model cost (USD) & 1.266 & 0.690\\
\rowcolor{nvidiagreen!5}
End-to-end time (min) & 10.12 & 6.81\\
\bottomrule
\end{tabularx}
\end{table}

%% file: tables/robowild-acceptance.tex
\begin{table}[!htbp]
\centering
\caption{Final RoboWild performance after 30 strategy updates from three
harness initializations.}
\label{tab:robowild-acceptance}
\reporttable
\begin{tabularx}{\linewidth}{@{}Xrrr@{}}
\toprule
\tablehead{Initialization} & \tablehead{Mean progress} & \tablehead{Native successes} & \tablehead{Success (\%)}\\
\midrule
From scratch & 0.293 & 1/40 & 2.5\\
Harness Pre-training & 0.392 & 2/40 & 5.0\\
\rowcolor{nvidiagreen!5}
Robota-Harness & 0.488 & 6/40 & 15.0\\
\bottomrule
\end{tabularx}
\end{table}

%% file: tables/cross-backbone.tex
\begin{table}[!htbp]
\centering
\caption{Direct cross-backbone transfer of Opus 5.5 harnesses to PEAR and GPT-6.2 Astra.
Each setting uses 340 episodes across 34 RoboDojo configurations.}
\label{tab:cross-backbone}
\reporttable
\begin{tabularx}{\linewidth}{@{}Xrrrr@{}}
\toprule
 & \multicolumn{2}{c}{\tablehead{PEAR}} & \multicolumn{2}{c}{\tablehead{GPT-6.2 Astra}}\\
\cmidrule(lr){2-3}\cmidrule(l){4-5}
\tablehead{Harness} & \tablehead{Success (\%)} & \tablehead{Task score} & \tablehead{Success (\%)} & \tablehead{Task score}\\
\midrule
Without harness & 2.1 & 0.030 & 40.0 & 0.474\\
Harness Pre-training & 16.8 & 0.212 & 48.5 & 0.563\\
\rowcolor{nvidiagreen!5}
Robota-Harness & \textbf{24.4} & \textbf{0.286} & \textbf{65.3} & \textbf{0.717}\\
\bottomrule
\end{tabularx}
\end{table}

%% file: tables/libero-transfer.tex
\begin{table}[!htbp]
\centering
\caption{Shared harness transfer to LIBERO. Opus 5.5 uses 10 LIBERO-Long
tasks with five unseen initial states each. Base Qwen3.8-27B uses 10
LIBERO-Goal and 2 LIBERO-Long tasks with four initial states each.}
\label{tab:libero-transfer}
\reporttable
\begin{tabularx}{\linewidth}{@{}Xrrr@{}}
\toprule
\tablehead{Setting} & \tablehead{Success} & \tablehead{Model cost (USD / episode)} & \tablehead{Model calls (median)}\\
\midrule
Opus 5.5, without harness & 28/50 (56\%) & 1.19 & 33\\
\rowcolor{nvidiagreen!5}
Opus 5.5 + Robota-Harness & \textbf{40/50 (80\%)} & \textbf{0.29} & \textbf{5}\\
Qwen3.8-27B, without harness & 1/48 (2\%) & -- & 26\\
\rowcolor{nvidiagreen!5}
Qwen3.8-27B + Robota-Harness & \textbf{18/48 (38\%)} & -- & \textbf{5.5}\\
\bottomrule
\end{tabularx}
\end{table}

%% file: sections/02-related-work.tex
\Needspace{5\baselineskip}
\section{Related Work}
\label{sec:related}

\paragraph{From robot interfaces to reusable execution knowledge.}
Robot-use agents depend on interfaces that connect model reasoning to
physical control. Skill selection, program generation, and execution
feedback allow agents to compose robot behavior~\citep{ahn2022saycan,
liang2022code,singh2023progprompt,huang2023innermonologue}. Spatial maps,
keypoint constraints, and visual marks ground those compositions in the
scene~\citep{huang2023voxposer,huang2025rekep,fang2024moka}. Recent RUA
systems add skill synthesis, editable robot
workspaces, perceptual tools, and common model
interfaces~\citep{fu2026capx,chu2026openrua,li2026roboharnessk1,
yuan2026unirobot}. Controlled studies show that the action interface,
history, and geometry affect execution~\citep{wang2026justrua}.
\methodname{} uses execution feedback across tasks to learn persistent
instructions and code for these interfaces.

\paragraph{Learning persistent instructions and code.}
Execution-guided search can revise agent code, prompts, reward programs,
and harnesses~\citep{hu2024adas,agrawal2025gepa,zhang2025dgm,
ma2023eureka,lou2026autoharness}. Embodied agents retain what they learn as
executable skills, repair guidance, and experiment
histories~\citep{wang2023voyager,
lu2026aspire,song2026embodiedrsi}. Other systems revise textual rules and
context code under validation gates~\citep{wang2026shaper,yang2026groundedrsi,
wang2026regenharness}. X-Harness studies perception, policy-code structure,
and model-call scheduling,
evolving and selecting policy-code candidates per task. It also evaluates
shared tool banks and cross-task skill
cards~\citep{lai2026agentic}. Our pre-training retains one strategy and
executable library evaluated across the source suite.

\paragraph{Shared harness pre-training.}
RPG and COAP learn assets shared across robot tasks. RPG
refines a common system prompt and skill library, validating both
individual and merged changes across tasks~\citep{wang2026rpg}. COAP
improves one shared stateful code library and executes it without a
runtime VLM~\citep{hu2026coap}. After consolidation, Robota-Harness uses
a model for online subgoal selection and initializes target-task adaptation.

\paragraph{Consolidation of learned capabilities.}
Generated functions and distilled memory routines can be cached and
reused as tools~\citep{cai2024latm,yuan2024craft,che2026resight}.
Agent as Policy reuses saved procedures and programs to reduce
execution time~\citep{jia2026agp}. Robota-RSI consolidates
capabilities learned during shared pre-training by composing tools into
skills exposed as native tools. These skills perform checks and bounded recovery in code,
while the model selects subgoals online. HERO uses consolidation to produce
closed-loop visuomotor policies~\citep{li2026hero}. Robota-RSI updates
executable skills with model weights fixed.

\paragraph{Transfer as reuse and as initialization.}
EmbodiedEvo and Meta-Harness study cross-model reuse of learned experience
and harness programs~\citep{li2026embodiedevo,
lee2026metaharness}.
Robot improvement can update model weights, policy code, or learning
recipes~\citep{tang2026pear,qu2026roboharness,xiao2026enpire}.
Our post-training revises a separate strategy for each target task while
keeping the model weights and inherited library fixed.
RPG freezes its shared system after common hardware
adaptation~\citep{wang2026rpg}. We compare initializations by their final
task performance after the same number of task-specific strategy updates.

%% file: sections/07-conclusion.tex
\section{Conclusion}
\label{sec:conclusion}

\methodname{} automates recursive self-improvement of robot-use harnesses
through coding-agent revisions and execution feedback, keeping model
weights fixed. Pre-training and consolidation produce the shared
\emph{Robota-Harness}. Post-training adapts independent copies to target
tasks. Both the pretrained and consolidated Opus 5.5 harnesses transfer
unchanged to PEAR and GPT-6.2 Astra. Consolidation improves task success and, on jointly
successful layouts, lowers Opus 5.5 model cost and PEAR token use.
Post-training from Robota-Harness outperforms learning from scratch on
RoboWild under the same 30-update budget and enables robot demonstrations.

%% file: sections/appendix.tex
\section{RoboDojo Task Selection}
\label{app:task-selection}

Table~\ref{tab:task-selection} lists the 15 tasks excluded from the 42-task
suite. Nine have distorted interaction mechanics and five have implausible
object or contact parameters. The review found no physics defect in the
remaining exclusion, Deposit Coin. Of the 27 retained tasks, ten have
reasonable object parameters. The other 17 have deviations, mainly excessive
mass, judged secondary to picking, placing, sorting, or stacking with the
simulator's strong gripper. We use the original physics parameters and scoring.

\input{tables/robodojo-task-selection}

\input{sections/appendix-robowild}

%% file: tables/robodojo-task-selection.tex
\begin{table}[!htbp]
\centering
\caption{RoboDojo tasks excluded after the physics review, grouped by
the review findings.}
\label{tab:task-selection}
\reporttable
\begin{tabularx}{\linewidth}{@{}>{\raggedright\arraybackslash}p{0.31\linewidth}>{\raggedright\arraybackslash}X@{}}
\toprule
\tablehead{Task} & \tablehead{Review finding}\\
\midrule
\multicolumn{2}{@{}l}{\tablegroup{Settings that distort the core interaction}}\\
Put Bottles into Dustbin & Bottle friction of 10,000 makes grasped bottles stick to the gripper.\\
Push T & A 0.35 kg block and high dynamic friction distort pushing.\\
Swap T & High friction causes the blocks to resist sliding.\\
Sweep Blocks & Small cubes are unusually heavy and have high dynamic friction.\\
Fold Clothes & Cloth uses twice the gravity scale and excessive stretch stiffness.\\
Pour Liquid into Cup & High liquid damping and a velocity cap distort flow.\\
Pour by Language & Uses the same liquid settings.\\
Store Laptop and Headphones & The hinge cannot hold the laptop lid open.\\
Plug in Charger & The plug bounces and the light socket moves during insertion.\\
\midrule
\multicolumn{2}{@{}l}{\tablegroup{Implausible object or contact settings}}\\
Fill Egg Holder & Eggs weigh 0.3 kg, and robot self-collision is disabled for this task.\\
Fill Pen Holder & The holder's static friction is much lower than its dynamic friction.\\
Cover Blocks & Cubes measuring 2.5 cm weigh 0.35 kg.\\
Insert Key & A 6 cm key weighs 0.2 kg.\\
General Pickup & Clutter objects without a mass default to 0.5 kg.\\
\midrule
\multicolumn{2}{@{}l}{\tablegroup{Other exclusion}}\\
Deposit Coin & The slot collider was reviewed. Successful insertion was observed and no correction was listed.\\
\bottomrule
\end{tabularx}
\end{table}

%% file: sections/appendix-robowild.tex
\section{RoboWild Tasks and Post-Training Protocol}
\label{app:tasks}

\subsection{Target Tasks}

Table~\ref{tab:robowild-tasks} lists ten Mobile ALOHA tasks. Their scenes, physics,
and native completion criteria stay fixed.

\input{tables/robowild-tasks}

\Needspace{5\baselineskip}
\subsection{Adaptation and Evaluation Protocol}
\label{app:transfer-protocol}

\paragraph{Progress and native success.}
Successful episodes receive progress 1. For other episodes, progress is the
fraction of evaluator terms that change from false during initial scene
settling to true after final settling. Per-object terms count individually.

For task $i$ and RSI step $r$, let $q_{i,r}$ be candidate progress averaged
over four episodes. The development curve weights all ten tasks equally:
\begin{equation}
 Q(r)=\frac{1}{10}\sum_{i=1}^{10}\max_{0\leq k\leq r}q_{i,k}.
\end{equation}

Final evaluation uses the strategy with the highest development progress.

\input{tables/robowild-per-task}
\input{tables/robowild-acceptance-per-task}

On Pack Eggs, strategy revisions reserve control steps for closing the lid,
adjust grasp offsets, and verify closure. These changes produce development
successes, but all three selected strategies fail the final tests.

%% file: tables/robowild-tasks.tex
\begin{table}[!htbp]
\centering
\caption{The ten RoboWild target tasks and desired behaviors for
task-specific post-training on Mobile ALOHA.}
\label{tab:robowild-tasks}
\reporttable
\begin{tabularx}{\linewidth}{@{}lX@{}}
\toprule
\tablehead{Task} & \tablehead{Target behavior}\\
\midrule
01-01 Hang Keychain & Hang the keychain on the wall holder.\\
04-02 Organize Screwdrivers & Insert six screwdrivers into the pegboard, ordered by size.\\
10-03 Assemble Standees & Assemble two mouse standees and stand them in front of the dock.\\
13-02 Insert Diffuser Reeds & Insert all four reeds into the diffuser bottle.\\
21-04 Move Board-Game Piece & Roll the die and move the yellow piece by the number rolled.\\
22-10 Cover Cake Stand & Place the dome on the cake stand.\\
27-06 Insert Bookmark & Insert the bookmark with its end visible, then close the notebook.\\
29-06 Rinse Carrot & Rinse the carrot in the sink.\\
36-03 Pack Eggs & Collect the eggs into the carton and latch the lid.\\
37-01 Sort Poker Chips & Stack chips by value and order the stacks from smallest to largest.\\
\bottomrule
\end{tabularx}
\end{table}

%% file: tables/robowild-per-task.tex
\begin{table}[!htbp]
\centering
\caption{Best RoboWild development performance under a budget of 124
evaluations per task and initialization.}
\label{tab:robowild-per-task}
\reporttable
\setlength{\tabcolsep}{4pt}
\begin{tabularx}{\linewidth}{@{}>{\raggedright\arraybackslash}X*{6}{>{\raggedleft\arraybackslash}p{0.105\linewidth}}@{}}
\toprule
\tablehead{Task} & \multicolumn{3}{c}{\tablehead{Best development progress}} & \multicolumn{3}{c}{\tablehead{Development success (\%)}}\\
\cmidrule(lr){2-4}\cmidrule(l){5-7}
 & \multicolumn{1}{c}{\shortstack{From\\scratch}} & \multicolumn{1}{c}{\shortstack{Harness\\Pre-training}} & \multicolumn{1}{c}{\shortstack{Robota-\\Harness}} & \multicolumn{1}{c}{\shortstack{From\\scratch}} & \multicolumn{1}{c}{\shortstack{Harness\\Pre-training}} & \multicolumn{1}{c}{\shortstack{Robota-\\Harness}}\\
\midrule
01-01 Hang Keychain & 0.500 & 0.250 & 1.000 & 50 & 25 & 100\\
04-02 Organize Screwdrivers & 0.050 & 0.200 & 0.000 & 0 & 0 & 0\\
10-03 Assemble Standees & 0.306 & 0.444 & 0.611 & 0 & 0 & 0\\
13-02 Insert Diffuser Reeds & 0.141 & 0.469 & 1.000 & 0 & 0 & 100\\
21-04 Move Board-Game Piece & 1.000 & 1.000 & 1.000 & 100 & 100 & 100\\
22-10 Cover Cake Stand & 0.023 & 0.068 & 0.068 & 0 & 0 & 0\\
27-06 Insert Bookmark & 0.889 & 0.889 & 0.889 & 0 & 0 & 0\\
29-06 Rinse Carrot & 0.333 & 0.250 & 0.917 & 0 & 0 & 75\\
36-03 Pack Eggs & 0.578 & 0.813 & 1.000 & 0 & 0 & 100\\
37-01 Sort Poker Chips & 0.306 & 0.250 & 0.333 & 0 & 0 & 0\\
\midrule
\rowcolor{nvidiagreen!5}
Mean & 0.412 & 0.463 & 0.682 & 15.0 & 12.5 & 47.5\\
\bottomrule
\end{tabularx}
\end{table}

%% file: tables/robowild-acceptance-per-task.tex
\begin{table}[!htbp]
\centering
\caption{Final RoboWild progress and native successes for the strategies
selected during task-specific post-training.}
\label{tab:robowild-acceptance-per-task}
\reporttable
\setlength{\tabcolsep}{4pt}
\begin{tabularx}{\linewidth}{@{}>{\raggedright\arraybackslash}X*{6}{>{\raggedleft\arraybackslash}p{0.105\linewidth}}@{}}
\toprule
\tablehead{Task} & \multicolumn{3}{c}{\tablehead{Final progress}} & \multicolumn{3}{c}{\tablehead{Native successes}}\\
\cmidrule(lr){2-4}\cmidrule(l){5-7}
 & \multicolumn{1}{c}{\shortstack{From\\scratch}} & \multicolumn{1}{c}{\shortstack{Harness\\Pre-training}} & \multicolumn{1}{c}{\shortstack{Robota-\\Harness}} & \multicolumn{1}{c}{\shortstack{From\\scratch}} & \multicolumn{1}{c}{\shortstack{Harness\\Pre-training}} & \multicolumn{1}{c}{\shortstack{Robota-\\Harness}}\\
\midrule
01-01 Hang Keychain & 0.250 & 0.000 & 0.000 & 1/4 & 0/4 & 0/4\\
04-02 Organize Screwdrivers & 0.000 & 0.100 & 0.000 & 0/4 & 0/4 & 0/4\\
10-03 Assemble Standees & 0.139 & 0.444 & 0.500 & 0/4 & 0/4 & 0/4\\
13-02 Insert Diffuser Reeds & 0.094 & 0.469 & 0.703 & 0/4 & 0/4 & 2/4\\
21-04 Move Board-Game Piece & 0.833 & 0.750 & 0.917 & 0/4 & 2/4 & 2/4\\
22-10 Cover Cake Stand & 0.000 & 0.068 & 0.045 & 0/4 & 0/4 & 0/4\\
27-06 Insert Bookmark & 0.833 & 0.889 & 0.778 & 0/4 & 0/4 & 0/4\\
29-06 Rinse Carrot & 0.167 & 0.167 & 0.833 & 0/4 & 0/4 & 2/4\\
36-03 Pack Eggs & 0.359 & 0.813 & 0.766 & 0/4 & 0/4 & 0/4\\
37-01 Sort Poker Chips & 0.250 & 0.222 & 0.333 & 0/4 & 0/4 & 0/4\\
\midrule
\rowcolor{nvidiagreen!5}
Overall & 0.293 & 0.392 & 0.488 & 1/40 & 2/40 & 6/40\\
\bottomrule
\end{tabularx}
\end{table}